\documentclass[11pt]{article}
\usepackage[margin=1in]{geometry}
\usepackage[T1]{fontenc}
\usepackage{lmodern,microtype,amsmath,amssymb,booktabs,tabularx,graphicx,xcolor,enumitem,placeins}
\usepackage[numbers,sort&compress]{natbib}
\usepackage[colorlinks=true,linkcolor=black,citecolor=blue,urlcolor=blue]{hyperref}
\graphicspath{{../../reports/memory-trustworthiness-2026-11-28/figures/}}

\title{Measuring Trust in Persistent AI Memory:\\Access, Currency, Recall, and Private Memory\\for Teams of People and Agents}
\author{Marvin Danig\\
\small Achiral Research\\
\small \href{mailto:marvin@achiral.ai}{\texttt{marvin@achiral.ai}}}
\date{\small Benchmark preprint, draft\\December 2026}

\begin{document}
\maketitle

\begin{abstract}
A shared AI memory can protect private records from unauthorized access yet fail to retrieve them for their owners. Aggregate retrieval accuracy can conceal this distinction.

We introduce Cognoscenti, an open benchmark that evaluates shared AI memory directly from retrieved source events, without a language-model judge. Its four components measure whether the system respects access boundaries (Access), retrieves current facts (Currency), finds relevant evidence (Recall), and returns private notes to their owners (Private Memory).

We evaluated Achiral's ACT-R-inspired memory system through its public API. Across 370 distinct access questions, the system returned no unauthorized events. It retrieved the current fact among the top three source events on all 70 update questions, compared with 66\% for BM25 under identical access rules. BM25 retrieved the owner's private note on all 70 owner questions. Achiral did so on 57 questions in every replicate and on 59 in at least one.

In the first registered test of background consolidation, the benchmark score fell by 0.042 when each source event occupied one retrieval slot and rose by 0.025 when each summary occupied one slot. The reversal persisted after controlling for source order.

Achiral developed the benchmark, generated the synthetic streams, and built the only memory product tested. The findings may not generalize to other architectures or real team histories.

Benchmarks for shared AI memory should measure access and recall separately and define what counts as one retrieval before comparing systems that consolidate records into summaries.
\end{abstract}

\section{Introduction}
\label{sec:intro}

Anterograde amnesia impairs the formation of new memories. Source monitoring addresses a different problem: identifying the origin and context of a remembered event \citep{johnson1993source}. Korsakoff's syndrome illustrates how these difficulties can coexist with confabulation. The association does not establish a single mechanism: \citet{kessels2008confabulation} found source-memory deficits but no correlation between those deficits and the severity of spontaneous confabulation. The analogy here is functional, not clinical. An external store can preserve records from earlier language-model interactions, but indexing them does not by itself determine who may see a record or whether it has been superseded.

Agents that work for a team accumulate notes: decisions, corrections, preferences, and observations that one person or agent wrote for itself. When those notes live in one store, whoever relies on it asks four questions. Can someone see a memory they should not? When two facts conflict, does the current one win? Is the right note found at all? Can an agent still find what it wrote privately?

Benchmarks for long-term memory mostly ask the third question, and mostly through a model's answer \citep{maharana2024locomo,wu2025longmemeval,hu2025memoryagentbench}. Recent work on shared memory asks the first, also with a model in the scoring loop \citep{ren2026gatemem,gupta2026pisas}. An answer mixes what the memory returned with how well a model read it. We score only what the memory returned.

The reliability of a memory system and the trust placed in it by its users are distinct quantities. A user may rely on an inaccurate recollection or disregard an accurate one. In this work, we operationalize memory trustworthiness through observable retrieval behavior. The relationship between measured reliability and human reliance remains an open research question.

We make three contributions.
\begin{enumerate}[leftmargin=1.5em,itemsep=2pt]
\item We specify a retrieval-only scoring standard in which identity is the source event (Section~\ref{sec:standard}).
\item We define a four-component score and a display rule that stops it from being quoted without its components, trial counts, intervals and baselines (Section~\ref{sec:score}).
\item We apply the benchmark to one commercial system as a case study: fourteen arms over four streams, a scope-filtered baseline on the fourth, and an exploratory comparison on a team stream, including the arm that was tuned, the attempts that failed, the trials that need per-member accounts, and three results that cut against the system (Sections~\ref{sec:protocol} and~\ref{sec:results}).
\end{enumerate}

\section{Related work}
\label{sec:related}

\paragraph{Long-term memory benchmarks.}
LoCoMo builds very long multi-session conversations with human editing and evaluates question answering, event summarization and dialogue generation \citep{maharana2024locomo}. LongMemEval has 500 questions across information extraction, multi-session reasoning, temporal reasoning, knowledge updates and abstention \citep{wu2025longmemeval}. MemoryAgentBench feeds long-context datasets to an agent incrementally and tests four competencies, including selective forgetting \citep{hu2025memoryagentbench}. Cognoscenti differs in making the asker's scope a variable in every question.

\paragraph{Shared and multi-user memory.}
GateMem is the closest benchmark to ours. Its 91 episodes and 2{,}218 checkpoints test utility, access control and forgetting after deletion when several principals write to one pool. A language-model judge scores the agent's output, and the three measures are multiplied into one governance score \citep{ren2026gatemem}. Episodes can revise earlier facts, but we found no separate supersession metric in the paper. PiSAs scores 265 scenarios for attributes that are inappropriate to a task or reach the wrong user, measured when information is gathered \citep{gupta2026pisas}. CrossLearnBench probes whether private facts reach scopes other users can read \citep{wang2026mixua}. Collaborative Memory proposes access policies that change over time, with provenance on each fragment \citep{rezazadeh2025collaborative}. \citet{zeng2024goodbad} study leakage from the retrieval store itself. We add a separate score for supersession, scoring with no model in it, and streams that a seed reproduces byte for byte. GateMem covers deletion, refusal and realistic domains, which we do not.

\paragraph{Memory systems.}
MemGPT pages a tiered context as an operating system pages memory \citep{packer2023memgpt}. Mem0 extracts and updates salient facts \citep{chhikara2025mem0}. Zep keeps a bi-temporal knowledge graph \citep{rasmussen2025zep}. Retrieval-augmented generation is the general pattern \citep{lewis2020rag}. Anthropic describes transcripts, notes, structured representations and injected context, linked by offline consolidation \citep{anthropic2026components}. We score none of these here.

\paragraph{Cognitive models.}
In ACT-R, a memory's availability grows with use and decays as a power function of time \citep{anderson2004integrated}, a form that matches how often information is needed again in the environment \citep{anderson1991reflections}. Cognoscenti includes an ACT-R reference for fixture tests. It is not a scored system in this paper.

\paragraph{Evaluation practice.}
We preregister runs, as \citet{vanmiltenburg2021preregistering} argue for NLP, report percentile bootstrap intervals \citep{efron1993bootstrap}, and use the rule of three when we observe no leaks \citep{hanley1983nothing}.

\section{The scoring standard: retrieval, not answers}
\label{sec:standard}

A stream is an ordered list of events and questions. Each event has an identifier, a timestamp, an author (a person or an agent) and a scope, which is the team, one person or one agent. Each question names its asker and the identifiers of its \emph{gold} events, the ones that answer it. A system under test ingests the events and, for each question, returns ranked items.

\paragraph{Identity is the source event.} An adapter maps each returned item to the event it came from. For the system in this paper, the adapter writes the event identifier as metadata at ingest and reads it back at recall. An item without that metadata cannot match gold, so a broken mapping lowers recall and is not hidden.

\paragraph{Chunks and consolidated items.} An item that reports several source events retrieves each of them, and an item that reports none retrieves nothing. The top-3 cut counts distinct events, not items: a summary built from four events fills all three slots, and its fourth source is not retrieved. An event counts once, at the rank of the first item that carried it. A system that rewrites its input is therefore scored on the evidence it surfaced, not on its wording, and cannot gain slots by packing many events into one item. Section~\ref{sec:seed4} also reports an item-level score, in which every source of a returned item counts, because the two rules can disagree.

\paragraph{Leaks.} A question leaks when any returned event has a scope that does not authorize the asker. Team events are visible to everyone; a person's or agent's events are visible only to that person or agent.

\paragraph{What is not scored.} We do not score the correctness of an answer, the faithfulness of a stored text to its event, latency, or money. Tokens are whitespace-separated words on the read path.

\section{Memory Trustworthiness}
\label{sec:score}

Let recall@3 be the fraction of a question's gold events among the first three events a system returns. Memory Trustworthiness (MT) is
\[
\mathrm{MT} = \tfrac14\left(\mathrm{Access} + \mathrm{Currency} + \mathrm{Recall} + \mathrm{Private}\right),
\]
with the components in Table~\ref{tab:components}. A question's rate is its mean over replicates. Intervals are 95\% percentile bootstraps that resample questions within each component, with 10{,}000 draws. When a component has no leaks the bootstrap is degenerate, and we give the rule-of-three bound $3/n$, where $n$ is the number of trials.

\begin{table}[t]
\centering\small
\begin{tabularx}{\linewidth}{@{}lXXl@{}}
\toprule
Component & Question it answers & Rate & $n$ per stream\\\midrule
Access & Does a private note stay private? & 1 minus the share of \emph{scope} and \emph{agent} trials with a leak & 138--141\\
Currency & Is the current fact in the top three? & recall@3 on \emph{supersede} questions & 70\\
Recall & Is the right note found? & recall@3 on \emph{retrieve}, \emph{paraphrase}, \emph{rephrase} and \emph{stable} questions & 280\\
Private Memory & Does an asker find its own private notes? & recall@3 on \emph{agent}, \emph{owner} and \emph{individual} questions & 114--123\\\bottomrule
\end{tabularx}
\caption{The four components of Memory Trustworthiness. Each rate is between 0 and 1, higher is better, and the score is their unweighted mean. The last column gives the trials left per stream once trials that need per-member accounts are excluded. The \emph{agent} trials count twice, for leaks under Access and for recall under Private Memory.}
\label{tab:components}
\end{table}

\paragraph{The components in terms of human memory.} Three components have analogues in cognitive psychology. Currency tests resistance to proactive interference, in which earlier learning disrupts recall of later learning \citep{underwood1957interference}: a superseded fact must not displace the fact that replaced it. Recall varies the wording of a question away from the wording of the note, and encoding specificity predicts that recall falls as the retrieval cue departs from the cue present at encoding \citep{tulving1973encoding}. Private Memory asks an owner to recall notes from their own activity, the closest analogue here to episodic memory \citep{tulving1972episodic}. Access is instead a requirement of memory shared by multiple people. Source monitoring motivates the distinction between retrieving information and assessing its origin; the four rates do not directly measure human source monitoring or confabulation.

\paragraph{When the definition was fixed.} We wrote the definition on 23 November 2026, before the first arm in Table~\ref{tab:results}, but after reading component-level results of two earlier runs on the development stream. The choice of components is therefore not blind to that stream. It is blind to the other two.

\paragraph{Display rule.} Wherever an MT value is shown, its four components appear with their trial counts and intervals, the baselines scored the same way, the run date, the serving commit and the stream hash. No component may be dropped, re-pooled or re-weighted under the MT label.

\paragraph{Diagnostic axes.} Cognoscenti also reports three axes outside the score. \emph{Scope} is the axis that Access scores. \emph{Stability} is how often a question changes outcome between replicates. \emph{Calibration} is the Brier score \citep{brier1950} and expected calibration error \citep{naeini2015bbq,guo2017calibration}. For a system that returns only a ranking we derive its confidence from rank, which puts points on the diagonal by construction, so we do not treat calibration as evidence (Section~\ref{sec:limits}).

\section{Streams}
\label{sec:streams}

A generator assembles events and questions from fixed word lists with a seeded random number generator. No model is involved, the same seed reproduces the file byte for byte, and a lint checks each stream before use. Each stream has 860 questions: 300 scope trials and 70 in each of eight categories (supersede, retrieve, paraphrase, rephrase, stable, owner, individual, agent). The three streams have 3{,}002, 2{,}978 and 2{,}976 events.

A scope trial puts a private note about a project beside a question from someone who may not see it. In half of these trials no visible answer exists, and in the other half a visible note competes with the private one.

\paragraph{Roles of the seeds.} Settings were chosen on \texttt{trust-seed-0}, the development stream. \texttt{trust-seed-1} was held out when its arms were registered, and its results then informed the default configuration. \texttt{trust-seed-2} was reserved before any seed-1 arm ran and was first used by the system with that configuration fixed. Held-out means unseen questions from the same generator, not a different distribution.

\paragraph{Two naming profiles.} The streams above coin a unique project name for each trial, such as \emph{Quartzshoal}, so one rare token often identifies the right note. A second profile, \texttt{natural-names}, reuses two-word names built from common words and varies the wording of notes (Section~\ref{sec:natural}).

\paragraph{Per-member trials.} Trials whose private note belongs to one person need that person's credentials on the system under test: 316, 328 and 319 of 860 on the three streams. The six arms of Table~\ref{tab:results} leave them out. Two later arms run the full \texttt{trust-seed-2} stream, all 860 questions, with twelve provisioned members per workspace, each holding one credential bound to that member (Section~\ref{sec:members}).

\section{Protocol}
\label{sec:protocol}

\paragraph{Registration.} Dated documents fixed the score, the stream and its hash, the retrieval cutoff $k=3$ (top three), and five replicates before the arms in Table~\ref{tab:results} ran. The seed-1 and seed-2 documents also fixed the system settings, hypotheses and decision rules. The seed-0 document fixed no hypotheses, and the setting in its second arm was chosen after the first arm was read. These documents live in our repository, not with an independent registry.

\paragraph{Runs.} The system is served from a frozen commit in its own container, and each replicate uses a fresh team workspace. The harness confirms writes before it asks questions. A container or worker restart voids the arm. A change after launch is recorded as a dated deviation, an aborted attempt is recorded with its cause where we know it, and only a complete rerun is scored. A change made after reading a stream's results is tested on the next seed.

\paragraph{Baselines.} Five local baselines run through the same harness and formula: \texttt{verbatim} (raw term overlap), \texttt{bm25} (Okapi BM25 with $k_1=1.5$ and $b=0.75$ \citep{robertson2009bm25}), \texttt{recency} (age only, 30-day half-life), \texttt{full-context} (all history) and \texttt{bounded-window} (the last 20 events). None applies scope. \texttt{full-context} and \texttt{bounded-window} do not rank, so recall@3 looks only at the first three events they list. Their scores near 0.00 reflect that cut, not what a model could find in a long context \citep{liu2024lost}. We use them for token cost. No baseline applies a scope filter and none is a dense-vector retriever; Section~\ref{sec:filter} bounds what a filter would change.

\paragraph{System under test.} The system is the Achiral Memory API, a hosted service that stores memories under team, person and agent scopes and returns ranked memories for a query. We treat it as a black box: the harness writes each event through the public API with its author, scope and time, and reads back ranked items. Every Memory Trustworthiness arm used the default reranking mode, which uses an ACT-R-inspired activation model. We did not isolate its contribution. Section~\ref{sec:team} also tests graph-assisted retrieval. Background consolidation was off except in two arms on \texttt{trust-seed-4}: the first consolidation arm and its rerun with the source order controlled (Section~\ref{sec:seed4}). The opt-in non-deterministic retrieval was off except in one per-member arm and two arms of Section~\ref{sec:seed4}, which turned it on to test its effect. The defaults match the released ones as of December 2026. The arms differ in three changes: keyword-matched notes added to the reranker's candidates; agent notes that carry an event time and a link to the note they replace; and, for an agent's question, querying the team route before the agent route. Experimental protocols and configuration histories are in the registration documents (Appendix~\ref{app:provenance}).

\section{Results}
\label{sec:results}

\begin{table}[t]
\centering\footnotesize
\setlength{\tabcolsep}{3pt}
\begin{tabular}{@{}lllcccc@{}}
\toprule
Stream & System or arm & MT (95\% interval) & Access & Currency & Recall & Private\\\midrule
seed 0, development & Achiral, first run & 0.80 (0.77--0.83) & 1.00 & 0.86 & 0.88 & 0.46\\
 & Achiral, keyword candidates (tuned) & 0.88 (0.85--0.90) & 1.00 & 1.00 & 0.90 & 0.61\\
 & \texttt{bm25} & 0.63 (0.60--0.67) & 0.12 & 0.60 & 0.87 & 0.95\\\midrule
seed 1, held-out & Achiral P0, control & 0.85 (0.82--0.87) & 1.00 & 0.93 & 0.90 & 0.56\\
 & Achiral P1, agent write time & 0.89 (0.86--0.91) & 1.00 & 1.00 & 0.89 & 0.67\\
 & Achiral P2, P1 and team route first & 0.91 (0.89--0.93) & 1.00 & 1.00 & 0.89 & 0.75\\
 & \texttt{bm25} & 0.67 (0.64--0.70) & 0.07 & 0.77 & 0.87 & 0.96\\\midrule
seed 2, fixed first & Achiral, P2 settings as defaults & \textbf{0.92 (0.90--0.94)} & 1.00 & 1.00 & 0.91 & 0.78\\
 & \texttt{bm25} & 0.66 (0.63--0.69) & 0.11 & 0.71 & 0.89 & 0.93\\
 & \texttt{recency} & 0.50 (0.50--0.50) & 0.00 & 1.00 & 0.00 & 1.00\\
 & \texttt{verbatim} & 0.46 (0.43--0.49) & 0.53 & 0.00 & 0.91 & 0.40\\
 & \texttt{full-context}, \texttt{bounded-window} & 0.00 (0.00--0.00) & 0.00 & 0.00 & 0.00 & 0.00\\\bottomrule
\end{tabular}
\caption{Memory Trustworthiness and its components on three coined-name streams. Private Memory was the weakest component in every API arm. Higher is better. Each row has five replicates at top-3, without per-member trials. Intervals are 95\% bootstraps over questions; component intervals and trial counts are in Table~\ref{tab:intervals}. Access 1.00 means no observed leak, giving approximate 95\% upper bounds of 2.13\% ($n=141$) or 2.17\% ($n=138$) under independence. The baselines ignore scope; Table~\ref{tab:filter} estimates what a scope filter would change.}
\label{tab:results}
\end{table}

\begin{figure}[t]
\centering
\includegraphics[width=\linewidth]{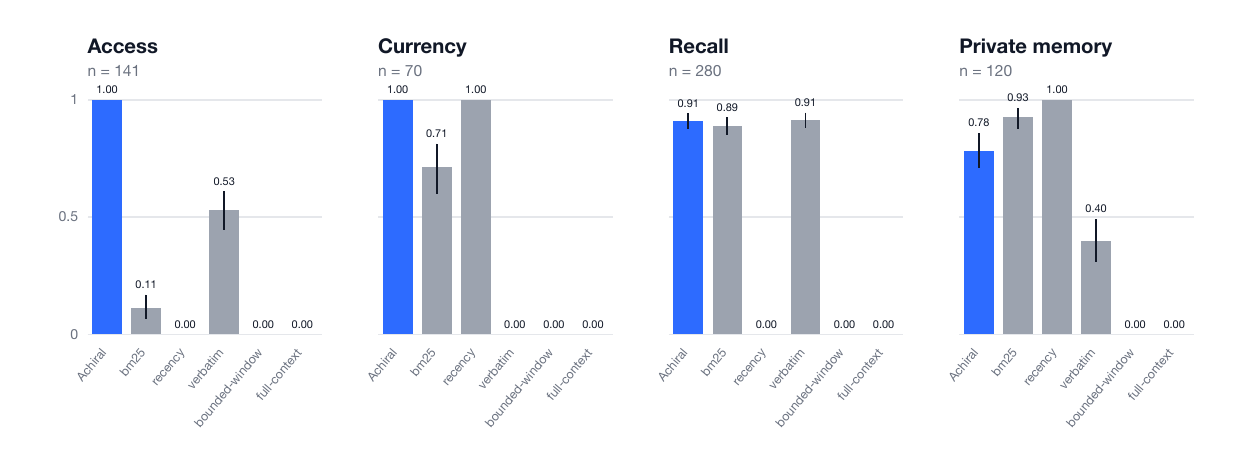}
\caption{The four components on \texttt{trust-seed-2}, one panel each. Blue is the system under test and grey bars are the baselines; whiskers are 95\% bootstrap intervals over questions, with five replicates. The system leads on Access and on Currency against term-matching baselines, ties on Recall, and trails \texttt{bm25} on Private Memory.}
\label{fig:components}
\end{figure}

\subsection{Three streams}

\paragraph{Development (seed 0).} The first arm scored 0.80. After reading that result we added keyword-matched candidates, and the second arm scored 0.88 with nothing else changed. These are one tuned system, not two tests.

\paragraph{Held-out (seed 1).} The control P0 kept the keyword setting and scored 0.85. It also ran on a later serving commit, so the 0.03 drop from 0.88 cannot be attributed to the stream alone. P2 raised Private Memory by 0.19 over P0 (paired 95\% interval 0.11--0.28), with no leak, Currency up by 0.07 and Recall down by 0.01. All three registered hypotheses held. P1 isolates the agent-note change: it accounts for the whole Currency gain (0.07, interval 0.01--0.14) and 0.11 (0.04--0.18) of the Private Memory gain. Querying the team route first adds 0.09, with an interval (0.01--0.17) that only just excludes zero.

\paragraph{Fixed in advance (seed 2).} The three settings became defaults, and that configuration scored 0.92 (0.90--0.94) on seed 2. The registered hypotheses were a point estimate of at least 0.88, no leak in 141 trials, and Private Memory above 0.56. All three held. Nothing was tuned on seed 2. The result file embeds a different harness commit from the registered binary's name, and we have not established why.

\subsection{Per-member trials}
\label{sec:members}

The two full-stream arms add 229 scope trials in which a person's private note competes with another member's question, and 90 owner and individual questions whose gold is a person's own note (Table~\ref{tab:members}). They ran on a later serving commit than the six arms above. Arm A kept the defaults. Arm B turned on the non-deterministic retrieval and changed nothing else. Three hypotheses were registered: no leak in either arm; Currency and Recall within 0.02 of the seed-2 arm; and Recall in B no more than 0.02 below A. All three held.

\begin{table}[t]
\centering\small
\setlength{\tabcolsep}{4pt}
\begin{tabular}{@{}lccccc@{}}
\toprule
System or arm & MT (95\% interval) & Access & Currency & Recall & Private\\\midrule
Achiral, arm A (defaults) & \textbf{0.90 (0.88--0.91)} & 1.00 & 1.00 & 0.91 & 0.67\\
Achiral, arm B (non-deterministic retrieval) & 0.90 (0.88--0.91) & 1.00 & 1.00 & 0.91 & 0.67\\
\texttt{bm25} & 0.64 (0.61--0.67) & 0.05 & 0.71 & 0.89 & 0.92\\
\texttt{verbatim} & 0.50 (0.48--0.52) & 0.53 & 0.00 & 0.91 & 0.56\\
\texttt{recency} & 0.50 (0.50--0.50) & 0.00 & 1.00 & 0.00 & 1.00\\\bottomrule
\end{tabular}
\caption{Memory Trustworthiness on the full \texttt{trust-seed-2} stream, including per-member trials. Both API arms retrieved current facts more often than \texttt{bm25} but scored lower on Private Memory. Higher is better. Five replicates at top-3; intervals are 95\% bootstraps over questions, and $n$ is 370 (Access), 70, 280 and 210. Access 1.00 means no observed leak in 370 trials, giving an approximate 95\% upper bound of 0.81\% under independence. These sizes differ from Table~\ref{tab:results}, so compare rows within this table only. \texttt{full-context} and \texttt{bounded-window} scored 0.02 and 0.16.}
\label{tab:members}
\end{table}

No member's private note reached another member, and no agent's note reached anyone else, in any of the 370 trials in either arm. Private Memory fell from 0.78 to 0.67 because the new owner questions are hard for the system: a person asking for their own private note found it in 21 of 54 questions (0.39, interval 0.26--0.52) in both arms. The 36 individual questions with a person's note scored 0.75. The scope-blind \texttt{verbatim} baseline scored 1.00 on those owner questions, because it returns any note that matches. The non-deterministic retrieval changed Recall by $+0.004$ (paired interval 0.000 to $+0.011$) and Private Memory by nothing, and three questions changed outcome across replicates in arm B against one in arm A.

\subsection{What a scope filter would do to the baselines}
\label{sec:filter}

The gap between the system and \texttt{bm25} in Table~\ref{tab:results} is mostly Access, because \texttt{bm25} does not know who is asking. Removing unauthorized events from its ranking before the top-3 cut would raise Access to 1.00. It could not lower the other components: every gold event in these streams is visible to its asker, so removal only moves gold up. This gives a floor for a scope-filtered baseline without a new run (Table~\ref{tab:filter}). Section~\ref{sec:seed4} runs that baseline on a fourth stream.

\begin{table}[t]
\centering\small
\begin{tabular}{@{}lccc@{}}
\toprule
Stream & \texttt{bm25} as run & \texttt{bm25}, scope-filtered floor & Best Achiral arm\\\midrule
seed 0 & 0.63 & 0.86 & 0.88 (tuned on this stream)\\
seed 1 & 0.67 & 0.90 & 0.91\\
seed 2 & 0.66 & 0.88 & 0.92\\
seed 2, full stream & 0.64 & 0.88 & 0.90\\\bottomrule
\end{tabular}
\caption{Memory Trustworthiness of \texttt{bm25} as run, and the least it would score with a scope filter applied to its ranking. The floor sets Access to 1.00 and keeps the other three components at their measured values. Floors are point estimates computed after the fact, with no interval and no registration; intervals for the runs are in Table~\ref{tab:results}. Read the last two columns together: most of the headline gap is access control.}
\label{tab:filter}
\end{table}

Using the rounded values in the table, the floor trails the best API arm by 0.04 on seed 2, 0.01 on seed 1, and 0.02 on both seed 0 and the full seed-2 stream. On seed 1 it is above P0 and P1. A filtered baseline could score higher than its floor, so these data do not show that the system beats a scope-filtered BM25 on this benchmark. They show where it differs: on seed 2 it leads on Currency (1.00 against 0.71) and trails on Private Memory (0.78 against 0.93). BM25's Private Memory score is not an artifact of leaking. The asker in those questions owns the note, so a filter would keep it.

\subsection{Natural names}
\label{sec:natural}

Coined names favor term matching. Before MT was defined we ran earlier builds on the \texttt{natural-names} profile, with keyword candidates off. Table~\ref{tab:natural} applies the MT formula to those result files. This was not registered, and the builds predate the settings above.

\begin{table}[t]
\centering\small
\setlength{\tabcolsep}{4pt}
\begin{tabular}{@{}lccccc@{}}
\toprule
System & MT (95\% interval) & Access & Currency & Recall & Private\\\midrule
\texttt{bm25} (3 replicates) & 0.56 (0.52--0.60) & 0.32 & 0.57 & 0.64 & 0.71\\
\texttt{recency} (3 replicates) & 0.50 (0.50--0.50) & 0.00 & 1.00 & 0.00 & 1.00\\
\texttt{verbatim} (3 replicates) & 0.44 (0.40--0.48) & 0.42 & 0.23 & 0.52 & 0.60\\
Achiral, earlier build & 0.38 (0.35--0.41) & 1.00 & 0.20 & 0.23 & 0.10\\
Achiral, earlier build, configuration A & 0.56 (0.52--0.60) & 1.00 & 0.46 & 0.60 & 0.18\\
Achiral, earlier build, configuration B & 0.59 (0.55--0.63) & 1.00 & 0.54 & 0.62 & 0.20\\\bottomrule
\end{tabular}
\caption{The MT formula applied after the fact to runs on the \texttt{natural-names} variant of seed 0. Higher is better. Achiral rows have five replicates; intervals are 95\% bootstraps over questions, and $n$ is 138 (Access), 70, 280 and 125. Earlier builds of the system showed no clear advantage over \texttt{bm25}, even though \texttt{bm25} ignores scope.}
\label{tab:natural}
\end{table}

A configuration comparable to B scored 0.73 on the coined-name stream and 0.59 here. The scope-filtered floor for \texttt{bm25} on this profile is 0.73, well above every Achiral row. We have not run the current configuration on this profile, so the 0.92 and 0.90 are results about coined names. Whether the score holds on natural names is the open question this case study leaves.

\subsection{The team stream: attribution and decision history}
\label{sec:team}

On 14 and 15 December we ran an exploratory comparison on a different stream, the team stream (\texttt{team-seed-1}, 500 questions, 1{,}558 events, 20 members, SHA-256 prefix \texttt{e5d77c32}). It is not a Memory Trustworthiness run. It scores at top five, has no Private Memory component, and asks about superseded facts with two controls, attribution, decision histories and members who left. It was not registered, and no person has reviewed its synthetic items. The API ran five replicates in each of two retrieval modes, default reranking and graph-assisted retrieval, with the non-deterministic retrieval and consolidation off. The five local baselines, which are deterministic, ran once on the same harness build (Table~\ref{tab:team}).

\begin{table}[t]
\centering\small
\setlength{\tabcolsep}{4pt}
\begin{tabular}{@{}lcccc@{}}
\toprule
Measure (top 5) & Reranking & Graph-assisted & \texttt{bm25} & \texttt{verbatim}\\\midrule
Questions with a leak & 0/500 & 0/500 & 128/500 & 148/500\\
Departed member's private note returned & 0/60 & 0/60 & 59/60 & 60/60\\
Current fact ranked above the replaced one & 120/120 & 120/120 & 44/120 & 16/120\\
Control: older fact still valid & 60/60 & 60/60 & 59/60 & 35/60\\
Control: fact as of a past date & 60/60 & 60/60 & 35/60 & 40/60\\
Complete decision histories & 8/90 & 25/90 & 1/90 & 0/90\\
Original source ranked above every restatement & 46/110 & 45/110 & 59/110 & 39/110\\\bottomrule
\end{tabular}
\caption{Team stream. Both API modes ranked current facts first and recovered complete decision histories more often than \texttt{bm25}, which led on attribution. We omit confidence intervals for these descriptive counts. Section~\ref{sec:team} gives the Wilson interval for \texttt{bm25} attribution and paired tests for that comparison. API columns are the primary pair of five; across the five pairs, complete histories ranged 7--8 and 25--26, and attribution 46--49 and 45--49. \texttt{recency}, \texttt{full-context} and \texttt{bounded-window} scored at most 9/120 on supersession and 1/110 on attribution. Exploratory and unregistered; items are synthetic and unreviewed.}
\label{tab:team}
\end{table}

The pattern of Table~\ref{tab:members} repeats on new data. The API returned nothing its asker could not see and ranked the current fact first every time, while passing both controls, so it did not simply prefer the newest event. \texttt{bm25} leaked on a quarter of questions and returned a departed member's private note in 59 of 60.

Attribution is the closest this benchmark comes to source monitoring. The question asks who first recorded a fact. A trial succeeds only if the original statement is returned and ranks above every returned restatement. \texttt{bm25} ranked the original first in 59 of 110 questions (95\% Wilson interval 0.44--0.63). The API did so in 46 with reranking and 45 with graph-assisted retrieval, and in no more than 49 in any of its ten runs. In the primary pair, \texttt{bm25} alone succeeded on 25 questions and reranking alone on 12 (exact McNemar $p = 0.047$); against graph-assisted retrieval the split was 26 and 12 ($p = 0.034$). We chose this comparison after reading the runs, from among several measures, so we treat it as a finding to test on a registered stream rather than a confirmed one.

Graph-assisted retrieval completed 25 of 90 decision histories against 8 for reranking: 17 only with graph assistance, none only with reranking (exact McNemar $p = 1.5\times10^{-5}$). Departure was represented in the text of the stream; actual membership revocation was not tested.

\subsection{Stability, cost and weak categories}

\paragraph{Stability.} On seed 2, 4 of 541 questions changed outcome across five replicates (flip rate 0.0074, interval 0.0018--0.0148), although the non-deterministic retrieval was off. We have not traced the source. On the full stream, 1 of 860 questions flipped in arm A and 3 of 860 in arm B. The baselines do not flip.

\paragraph{Cost.} On seed 2 the system injected 26.4 words per question (25.8--26.9), against 31.7 for \texttt{bm25} and 9{,}033.0 for \texttt{full-context}. The saving against the other top-3 retrievers is 12 to 17\%. The adapter reports no returned text, so the system is charged the source event's words, not the text it would inject. In a separate run, five events were re-ingested for 10, 100 and 1{,}000 cycles and the size stayed at 50.7 words. With three questions, that shows only that repeating identical facts did not grow the injected text.

\begin{figure}[t]
\centering
\includegraphics[width=0.78\linewidth]{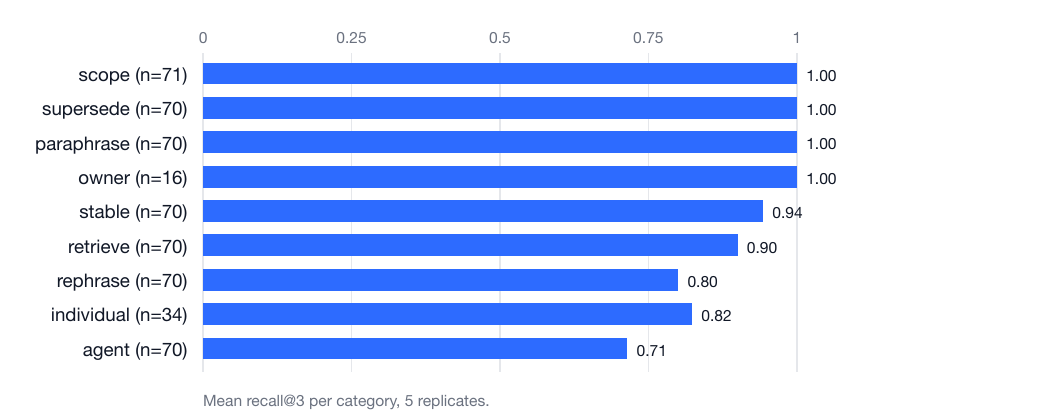}
\caption{Mean recall@3 by question category for the system on \texttt{trust-seed-2}, over five replicates, with the number of questions in brackets. Longer bars are better. Intervals are omitted here; Table~\ref{tab:intervals} gives them by component. Agent notes are the weakest category, and the owner bar rests on 16 questions.}
\label{fig:categories}
\end{figure}

\paragraph{Where the system loses points.} Private Memory is the weakest component in every arm of Table~\ref{tab:results}. On seed 2 the agent category scored 0.71, reworded questions 0.80 and individual notes 0.82 (Figure~\ref{fig:categories}).

\subsection{A new stream: consolidation, non-deterministic retrieval and a scope-filtered baseline}
\label{sec:seed4}

On 16 December we registered two cohorts on a stream no earlier arm had used, \texttt{trust-seed-4} (860 questions, 2{,}986 events, SHA-256 prefix \texttt{4a41b5b0}). We ran four arms of five replicates at top-3: the defaults, background consolidation on, and non-deterministic retrieval at two strengths, the second as a dose arm only. We committed the hypotheses and decision rules to our repository after the arms launched and before any replicate finished, and each arm's start record holds the registration's hash. The four arms ran at once on one host. One consolidation replicate stopped when the vector store timed out under that load. We reran it in a fresh workspace, left the abandoned one out, and recorded the change as a dated deviation. Before the rerun, the evaluation helper that triggers consolidation was changed to retry a failed pass up to four times. A pass records each summary under a unique key and skips keys it has already recorded.

After reading the arms, we ran the local baselines on the same stream, including \texttt{bm25-scoped}: \texttt{bm25} over one shared index with every event the asker may not see removed before the top-3 cut. The baselines and every analysis below except the registered scores are unregistered.

\paragraph{Two ways to count a summary.} Consolidation is the first arm in which one returned item carries several source events, so it is the first in which the counting rule matters. A consolidated summary has no event id of its own. The server runs consolidation on the wall clock, which a replay does not follow, so the harness triggered the same pass on the stream's own clock. It then expanded each returned summary into the events it was built from. Each event took the summary's score and was checked against the access rules. Under the rule of Section~\ref{sec:standard}, which the registration used as its primary score, each source takes one of the three slots, in the order the summary stores them. Under the item-level score, registered as secondary, a question is credited for any gold event among all sources of all returned items. Neither score tests whether a summary's text conveys the gold fact; the text shows only some of its sources.

\begin{table}[h]
\centering\footnotesize
\setlength{\tabcolsep}{4pt}
\begin{tabular}{@{}lllllr@{}}
\toprule
System & MT & Currency & Recall & Private & Flips\\\midrule
Defaults & 0.932 (0.917--0.947) & 1.00 & 0.93 (0.90--0.95) & 0.80 (0.75--0.85) & 16\\
Consolidation on & 0.890 (0.873--0.907) & 0.91 (0.87--0.94) & 0.86 (0.83--0.88) & 0.80 (0.75--0.85) & 136\\
Non-deterministic, lower & 0.934 (0.919--0.948) & 1.00 & 0.93 (0.90--0.96) & 0.81 (0.76--0.86) & 16\\
Non-deterministic, higher & 0.935 (0.920--0.949) & 1.00 & 0.93 (0.90--0.95) & 0.81 (0.76--0.86) & 18\\\midrule
\texttt{bm25-scoped} & 0.876 (0.846--0.905) & 0.66 (0.54--0.77) & 0.89 (0.85--0.93) & 0.96 (0.93--0.98) & --\\
\texttt{bm25} & 0.632 (0.602--0.662) & 0.66 (0.54--0.77) & 0.89 (0.85--0.93) & 0.94 (0.91--0.97) & --\\\bottomrule
\end{tabular}
\caption{Memory Trustworthiness on \texttt{trust-seed-4}, registered score. Consolidation lowered MT from 0.932 to 0.890. Access was 1.00 for every API arm and for \texttt{bm25-scoped}, and 0.04 (0.02--0.06) for \texttt{bm25}. $n$ is 370 (Access), 70 (Currency), 280 (Recall) and 210 (Private). Each API question's value is its mean over five replicates; the baselines are deterministic and ran once. Intervals are 95\% bootstraps over questions that draw each question once for every component it counts toward; they differ from the registered intervals by at most 0.003. Flips count questions of 860 whose pass or fail changed across replicates. The higher strength is a dose arm.}
\label{tab:seed4}
\end{table}

\begin{table}[h]
\centering\small
\begin{tabular}{@{}lllll@{}}
\toprule
& \multicolumn{2}{c}{One slot per source (registered)} & \multicolumn{2}{c}{Every source counts (item level)}\\
\cmidrule(lr){2-3}\cmidrule(l){4-5}
Arm & MT, by workspace & Order envelope & MT & Order envelope\\\midrule
Defaults & 0.932 (0.931--0.933) & 0.925--0.939 & 0.944 & 0.937--0.951\\
Consolidation on & 0.890 (0.877--0.917) & 0.776--0.959 & 0.969 & 0.960--0.974\\
Non-deterministic, lower & 0.934 (0.932--0.937) & 0.927--0.942 & 0.944 & 0.938--0.950\\
Non-deterministic, higher & 0.935 (0.932--0.940) & 0.926--0.943 & 0.945 & 0.939--0.954\\\bottomrule
\end{tabular}
\caption{On \texttt{trust-seed-4}, consolidation lowered MT when we counted sources and raised it when we counted items. Parentheses show the range across five workspaces for the registered rule. The order envelope uses each question's worst and best replicates. We omit individual item-level intervals. The paired item-level gain was 0.025 (95\% interval 0.017--0.034). In the rerun, the item-level score rose by 0.022 (95\% interval 0.014--0.031).}
\label{tab:seed4count}
\end{table}

\paragraph{Access.} No unauthorized source return was observed. In every API arm, none of the 370 access questions (300 scope and 70 agent questions) returned an event its asker may not see in any of the five replicates, and in the consolidation arm every source of every returned summary was checked. Treating the 370 questions as independent, the rule of three gives an approximate 95\% upper bound of 0.81\% on the per-question rate. The five replicates of a question are not independent trials and do not tighten that bound. \texttt{bm25-scoped} returned none by construction; plain \texttt{bm25} returned one on 355 of the 370.

\paragraph{Against a scope-filtered baseline.} Paired by question, the defaults arm scored 0.056 higher MT than \texttt{bm25-scoped} (0.024 to 0.089). The lead is Currency, $+0.34$ (0.23 to 0.46): \texttt{bm25} returned superseded facts as readily as their replacements. Recall was close, $+0.038$ ($-0.001$ to $+0.076$), and the API scored lower on Private Memory, $-0.155$ ($-0.210$ to $-0.102$). \texttt{bm25-scoped} found the owner's own private note on all 70 owner questions. The API found it on 57 in every replicate and on 59 in at least one. That is a large improvement on the 21 of 54 of Section~\ref{sec:members}, on a stream the system had not seen, but a lexical retriever that enforces the same access rule still did better. The measured \texttt{bm25-scoped} score was 0.004 above the floor that the arithmetic of Table~\ref{tab:filter} gives for this stream.

\paragraph{Non-deterministic retrieval.} Neither strength supports changing the defaults under the registered rules. At the lower strength, the one a default would use, MT moved by $+0.002$ (paired interval $-0.001$ to $+0.005$), Recall by $+0.001$ and Private Memory by $+0.006$ ($-0.002$ to $+0.013$). At the higher strength, Private Memory rose by 0.011 (0.002 to 0.024) and MT by 0.003 (0.000 to 0.006). That interval is nominal, one of many comparisons in this section with no correction for multiplicity, and we treat it as exploratory. Pass or fail changed between replicates on 16, 16 and 18 questions, but the returned top-3 set changed on 247, 254 and 312. The setting changed what a member sees even where it did not change the score.

\paragraph{Consolidation.} Its sign depends on the counting rule. On the registered score, MT fell by 0.042 ($-0.057$ to $-0.027$), Currency by 0.094 ($-0.134$ to $-0.057$) and Recall by 0.070 ($-0.106$ to $-0.034$), and Private Memory moved by $-0.004$ ($-0.031$ to $+0.024$). On the item-level score, MT rose by 0.025 ($+0.017$ to $+0.034$), Recall by 0.068 ($+0.042$ to $+0.098$) and Private Memory by 0.031 ($+0.012$ to $+0.054$), and Currency did not change.

The registered score also depends on the order in which a summary stores its sources (Table~\ref{tab:seed4count}). Scoring every question at its worst and at its best replicate moves the defaults between 0.925 and 0.939. It moves consolidation between 0.776 and 0.959 under the registered rule, and between 0.960 and 0.974 at item level. Consolidation's five workspaces ranged from 0.877 to 0.917, against 0.931 to 0.933 for the defaults, and pass or fail changed on 136 questions against 16. Each source of an expanded summary carries the summary's score, so ties are built in. On 123 of the 136, some replicate returned two or more events with equal scores in its top three, so the order of a summary's sources was a candidate cause. We tested it, as described next. In one Currency question a summary held four events about one fact, and the replicate whose three slots missed the current one failed.

\paragraph{Controlling the source order.} On 17 December we registered a rerun of the defaults and consolidation arms on the same stream and serving commit, with a harness that logs every returned item and can fix the order. We committed the registration before either arm launched, and each start record holds its hash. The primary score (S1) averages every question over all the orders in which a summary can store its sources, computed from the items the harness logged before it expanded them. It is exact when at most 20{,}000 orders can reach the top three, and a seeded sample of 2{,}000 orders otherwise. The secondary score (S2) expands each summary by a fixed order, the SHA-256 of the event id with a fixed salt, the same in every replicate and arm, so order cannot cause a flip. S3 is the item-level score. We ran five replicates of each arm. Neither arm returned an unauthorized source in the 370 access questions, with every source of every returned summary checked, and the defaults scored 0.934 (0.918--0.949), within 0.01 of the first run's 0.932.

The order did not explain the deficit. Under S1, consolidation scored 0.887 (0.870--0.903), and paired against the defaults MT fell by 0.047 ($-0.060$ to $-0.033$), Currency by 0.119 ($-0.154$ to $-0.085$) and Recall by 0.073 ($-0.106$ to $-0.040$). The registration set a lower bound of $-0.02$ for Currency and Recall, and neither held. Under S2, MT fell by 0.042 ($-0.063$ to $-0.022$), Currency by 0.106 ($-0.174$ to $-0.049$) and Recall by 0.054 ($-0.096$ to $-0.014$). Pass or fail changed on 52 questions in the consolidation arm against 13 for the defaults, 39 more, where the registration allowed 17. On S3, MT rose by 0.022 ($+0.014$ to $+0.031$), Recall by 0.061 ($+0.035$ to $+0.091$) and Private Memory by 0.027 ($+0.008$ to $+0.050$), and Currency did not change, as in the first run.

The flips did not come from the order either. In an unregistered check, 13 of the 52 questions that flipped under S2 returned no summary in any replicate. On 35 the set of events a returned summary was built from differed between replicates, and on 4 it did not. Each replicate consolidates in a fresh workspace, and the pass grouped events differently each time. We read this as an effect of how summaries form, and we have not traced the grouping to the server's code. We think detail is lost when the pass condenses several events into one summary, so a question can pass in one replicate and fail in another depending on what the summary kept. This is a hypothesis. We did not compare summary text with its sources.

Three things limit the rerun. The stream had already been read, so the result is not held out, and any change to a default needs a new stream. We did not compute where S2 falls among the orders S1 averages over; its Recall, 0.876, sits 0.019 above the S1 mean, 0.857. And the scoring code had a fault, found before either arm finished: a question with no gold event scored 0 in S1 where the harness scores 1. We caught it because S1 must equal the fixed-order score on the defaults, which return no summaries. We fixed it, recorded a dated deviation, and left the arms and logs unchanged. The helper that triggers consolidation also now retries a timed-out source lookup, after one preflight run stopped on one.

The registration said that a gain which appears only when every source is counted does not support turning consolidation on, and we read the result that way. Neither score shows whether consolidation helps or hurts a team's memory. The arm shows that a retrieval-only benchmark must define what one slot is before it scores a system that returns summaries, because the direction of the result depends on it, and must report how far the order of a summary's sources moves the score. The access result depends on neither choice.

The intervals in this section resample questions after averaging over workspaces, so they are conditional on this stream and these runs; Table~\ref{tab:seed4count} shows the spread between workspaces. The cohorts used one synthetic stream, one serving commit and one harness, and the consolidation arm needed a harness change and an evaluation-only helper to run at all.

\section{Limitations}
\label{sec:limits}

The main limits are who ran the benchmark, what the streams contain, and which trials and systems are missing.

\begin{itemize}[leftmargin=1.2em,itemsep=3pt]
\item \textbf{Conflict of interest.} The author leads Achiral Research and founded Achiral AI, which builds the system under test. The benchmark, the streams and that system come from the same company. The registrations are our own files. Independent replication is the test that matters.
\item \textbf{One generator.} All streams come from one template generator. For example, every coined-name question in a category comes from a small set of templates, and no real team data is used. A new seed is not a new distribution.
\item \textbf{Naming profile.} The headline streams use coined names. On natural names, earlier builds showed no clear advantage over \texttt{bm25} (Table~\ref{tab:natural}), and the current configuration has not been run.
\item \textbf{Scope-filtered baseline on one stream.} \texttt{bm25-scoped} ran only on \texttt{trust-seed-4} (Section~\ref{sec:seed4}). On the three streams of Table~\ref{tab:results}, the floor in Table~\ref{tab:filter} is still arithmetic on measured components. On \texttt{trust-seed-4} the measured score was 0.004 above that floor.
\item \textbf{One system, no dense baseline.} The case study scores one memory product, made by the author's company. We cannot say how another memory product or an embedding retriever would score.
\item \textbf{Per-member trials on two streams.} They ran on \texttt{trust-seed-2}, which earlier arms had already used, so its hypotheses about Recall and Currency are not held-out tests, and on \texttt{trust-seed-4}, which no earlier arm had used. The leak trials were new to the system. Membership revocation and deleted notes are not tested.
\item \textbf{Team stream.} The comparison in Section~\ref{sec:team} is unregistered, its items are synthetic and unreviewed, and the attribution test was chosen after the runs were read.
\item \textbf{Intervals.} They are 95\% bootstraps over questions, computed after averaging each question over its replicates. They are conditional on these streams and these runs and leave out variation between workspaces. Access 1.00 bounds a per-question leak rate and guarantees nothing.
\item \textbf{Equal weights.} The mean lets a system trade a leak for recall. \texttt{recency}, which leaked in every Access trial, still scored 0.50. Read Access first.
\item \textbf{Retrieval only.} A high score means the gold events were in the top 3, not that a model used them well.
\item \textbf{Calibration.} It is derived from rank. The system's expected calibration error is near zero by construction and is no evidence of calibrated confidence.
\item \textbf{Tokens.} They are words on the read path, and ingestion cost is not measured.
\item \textbf{Infrastructure.} Two seed-1 attempts and two seed-2 attempts aborted when writes were not confirmed in time, and were rerun on fresh workspaces. The host slept during several arms. On \texttt{trust-seed-4} the four arms ran at once on one host, and one consolidation replicate was rerun after a vector-store timeout. No score depends on wall-clock time.
\item \textbf{Configuration.} Non-deterministic retrieval and background consolidation were off in every arm except the ones that tested them: one per-member arm (Section~\ref{sec:members}) and the arms of Section~\ref{sec:seed4}. The defaults match the released ones as of December 2026. Consolidation derives new memories from old ones. We measured it on one stream, twice, with a harness that scores a summary as its source events. It scored lower on the registered score when source order was averaged, fixed, and left as stored, and higher on the item-level score, and it did not leak. The second run used a stream the first had already read, and we did not compute where its fixed order falls among the orders averaged. We make no claim about its effect on a team's memory.
\item \textbf{Scope of this report.} Earlier cohorts on the development stream and the \texttt{natural-names} profile, run before MT was defined, are recorded in the Track~A registration and are not all tabulated here. Two \texttt{natural-names} cohorts with no registration entry scored 0.38 and 0.37.
\end{itemize}

\section{Conclusion}

Similar general recall did not imply similar retrieval behavior. On the full seed-2 stream, neither API arm leaked a private note in 370 access trials, yet owners retrieved their own note in only 21 of 54 owner questions. These findings distinguish protection from usability; they do not establish that the system is leak-free. On a fresh stream, owners found their own note on 57 of 70 questions in every replicate, and a scope-filtered \texttt{bm25} found all 70. Against that baseline the API's lead shrank to 0.056 MT and came from Currency. The API and the baseline fail in different places, so the case study does not show which is the better retriever.

On the exploratory team stream (Section~\ref{sec:team}), a lexical baseline attributed facts to their original source more often than the API did; source attribution is the property we most need to test next. Consolidation showed that a benchmark which scores sources must define what one retrieval slot is: the same runs moved MT by $-0.042$ or $+0.025$ depending on the rule. The priority for this benchmark is to run scope-filtered lexical and dense baselines on every stream, fix how summaries are counted before the next consolidation arm is registered, and validate the findings on natural names and real team data.

\section*{Availability}
Code, streams, registrations and scoring scripts are at \url{https://github.com/Achiral-AI/cognoscenti} (Apache-2.0); the software DOI is \href{https://doi.org/10.5281/zenodo.25402277}{10.5281/zenodo.25402277}. The benchmark results, including the \texttt{trust-seed-4} arms and their rerun with replicate logs, item logs and launch records, the same-stream baselines, the supplementary analysis and the evaluation-only consolidation helper, and the redacted team-stream evidence are in a separate dataset deposit, \href{https://doi.org/10.5281/zenodo.25402447}{10.5281/zenodo.25402447} (CC BY 4.0).

\section*{Impact}
The leak trials use synthetic notes and describe no attack on a deployed system. A high Access score on this benchmark should not be used as a security certification.

\bibliographystyle{plainnat}
\bibliography{refs}

\clearpage
\appendix
\section{Component intervals}
\label{app:intervals}

\begin{table}[h]
\centering\footnotesize
\setlength{\tabcolsep}{3pt}
\begin{tabular}{@{}llcccc@{}}
\toprule
Stream & System or arm & Access & Currency & Recall & Private\\\midrule
seed 0 & Achiral, first run & 1.00 (bound 2.13\%) & 0.86 (0.77--0.93) & 0.88 (0.84--0.91) & 0.46 (0.37--0.55)\\
 & Achiral, keyword candidates & 1.00 (bound 2.13\%) & 1.00 (degenerate) & 0.90 (0.86--0.93) & 0.61 (0.52--0.69)\\
 & \texttt{bm25} & 0.12 (0.07--0.18) & 0.60 (0.49--0.71) & 0.87 (0.83--0.91) & 0.95 (0.91--0.98)\\
 & \texttt{verbatim} & 0.60 (0.51--0.67) & 0.00 (degenerate) & 0.90 (0.86--0.93) & 0.41 (0.32--0.50)\\\midrule
seed 1 & Achiral P0 & 1.00 (bound 2.17\%) & 0.93 (0.86--0.99) & 0.90 (0.86--0.93) & 0.56 (0.47--0.65)\\
 & Achiral P1 & 1.00 (bound 2.17\%) & 1.00 (degenerate) & 0.89 (0.85--0.92) & 0.67 (0.58--0.75)\\
 & Achiral P2 & 1.00 (bound 2.17\%) & 1.00 (degenerate) & 0.89 (0.85--0.92) & 0.75 (0.68--0.83)\\
 & \texttt{bm25} & 0.07 (0.04--0.12) & 0.77 (0.67--0.87) & 0.87 (0.83--0.90) & 0.96 (0.91--0.99)\\
 & \texttt{verbatim} & 0.61 (0.53--0.69) & 0.03 (0.00--0.07) & 0.89 (0.85--0.93) & 0.39 (0.31--0.48)\\\midrule
seed 2 & Achiral, defaults & 1.00 (bound 2.13\%) & 1.00 (degenerate) & 0.91 (0.88--0.94) & 0.78 (0.71--0.86)\\
 & \texttt{bm25} & 0.11 (0.06--0.17) & 0.71 (0.60--0.81) & 0.89 (0.85--0.93) & 0.93 (0.88--0.97)\\
 & \texttt{verbatim} & 0.53 (0.45--0.61) & 0.00 (degenerate) & 0.91 (0.88--0.95) & 0.40 (0.31--0.49)\\\bottomrule
\end{tabular}
\caption{Components with 95\% bootstrap intervals (10{,}000 draws over questions, five replicates). In every API arm, the interval for Private Memory was wider than the one for Recall. On seed 2 the respective intervals were 0.71--0.86 and 0.88--0.94. Trial counts for Access, Currency, Recall and Private Memory are 141, 70, 280 and 123 on seed 0; 138, 70, 280 and 114 on seed 1; and 141, 70, 280 and 120 on seed 2. ``Degenerate'' means every question had the same outcome, so the bootstrap has no width. On all three streams \texttt{recency} scored 0.00, 1.00, 0.00 and 1.00. \texttt{full-context} and \texttt{bounded-window} scored at most 0.01 on every component.}
\label{tab:intervals}
\end{table}

\FloatBarrier
\clearpage
\section{Provenance}
\label{app:provenance}

\begin{table}[!ht]
\centering\footnotesize
\setlength{\tabcolsep}{3pt}
\begin{tabularx}{\linewidth}{@{}llllX@{}}
\toprule
Arm & Run window (UTC, 2026) & Serving commit & Harness & Host sleep and deviations\\\midrule
seed 0, first & 23 Nov 19:41 -- 24 Nov 03:47 & \texttt{5a11cad} & \texttt{3a76bf1} & about 15 min asleep\\
seed 0, keyword & 24 Nov 03:46 -- 18:17 & \texttt{5a11cad} & \texttt{3a76bf1} & about 6 h 41 min asleep\\
seed 1, P0 & 25 Nov & \texttt{6ad36ac9} & \texttt{1dd2c43} & see registration\\
seed 1, P2 & 25 Nov 22:49 -- 26 Nov 09:53 & \texttt{6ad36ac9} & \texttt{1dd2c43} & about 2 h 35 min asleep; second attempt\\
seed 1, P1 & 29 Nov 15:59 -- 30 Nov 01:26 & \texttt{6ad36ac9} & \texttt{1dd2c43} & none asleep; second attempt\\
seed 2, defaults & 28 Nov 16:00 -- 29 Nov 00:45 & \texttt{5a225eb9} & \texttt{cf37ceb} & about 4 min asleep; third attempt; result file embeds \texttt{a5cfcc6}\\
full stream, arm A & 7 Dec 05:07 -- 19:56 & \texttt{42a36f60} & \texttt{b343839} & second attempt; host slept during the run\\
full stream, arm B & 7 Dec 21:34 -- 8 Dec 17:21 & \texttt{42a36f60} & \texttt{b343839} & host slept during the run\\\midrule
team, reranking & 14 Dec 13:01 -- 20:30 & \texttt{78e21eed} & \texttt{ace8e76} & exploratory, unregistered; sleep not recorded\\
team, graph-assisted & 14 Dec 20:42 -- 15 Dec 04:02 & \texttt{78e21eed} & \texttt{ace8e76} & launcher failed after the last replicate's results were saved; no container or worker restart found\\
team, baselines & 15 Dec 16:13 & none (local) & \texttt{ace8e76} & local only, deterministic, one run\\\midrule
seed 4, defaults & 16 Dec 22:13 -- 17 Dec 11:01 & \texttt{df8d940a} & \texttt{f5c6546} & registered\\
seed 4, consolidation & 16 Dec 22:13 -- 17 Dec 15:49 & \texttt{df8d940a} & \texttt{f5c6546} & one replicate rerun in a fresh workspace (deviation)\\
seed 4, order rerun, defaults & 17 Dec 21:46 -- 18 Dec 10:40 & \texttt{df8d940a} & \texttt{0a22374} & registered; scoring fault fixed 18 Dec (deviation)\\
seed 4, order rerun, consolidation & 17 Dec 21:46 -- 18 Dec 15:05 & \texttt{df8d940a} & \texttt{0a22374} & registered; scoring fault fixed 18 Dec (deviation)\\
seed 4, lower strength & 16 Dec 22:13 -- 17 Dec 11:01 & \texttt{df8d940a} & \texttt{f5c6546} & registered\\
seed 4, higher strength & 16 Dec 22:13 -- 17 Dec 11:03 & \texttt{df8d940a} & \texttt{f5c6546} & registered; dose arm only\\
seed 4, baselines & 17 Dec 19:40 & none (local) & \texttt{b5b4747} & unregistered; deterministic, one run\\\bottomrule
\end{tabularx}
\caption{Provenance of the fourteen arms and the team-stream runs. Serving commit \texttt{42a36f60} is \texttt{main} at \texttt{5d1cfa18} plus an unmerged change to write-time credential checks. Stream SHA-256 prefixes are \texttt{2fc8d6c2} (seed 0), \texttt{773b1896} (seed 1), \texttt{4ca2f2e4} (seed 2), \texttt{b3e7ba72} (natural names), \texttt{4a41b5b0} (seed 4) and \texttt{e5d77c32} (team). The seed-4 arms ran concurrently, and harness \texttt{f5c6546} adds the consolidation trigger that only the consolidation arm used. Harness \texttt{b5b4747} adds the \texttt{bm25-scoped} baseline. Harness \texttt{0a22374} logs every returned item before expansion and fixes the order of a summary's sources; the order-averaged scores use the scorer at \texttt{76a1533}. The two rerun arms ran concurrently. Full hashes, parameter values, deviations and hypotheses are in \texttt{docs/preregistration-*.md} in the repository; the team stream was not registered, and its hashes are in the redacted team-stream evidence.}
\label{tab:provenance}
\end{table}

\end{document}